\documentclass[journal]{IEEEtran}
\usepackage{graphics}
\usepackage{mathrsfs}
\usepackage{color}
\usepackage{amsfonts} 
\usepackage{color} 
\usepackage{float}
\usepackage{cite}
\usepackage{graphicx}
\usepackage{amsmath}
\usepackage{amsthm}
\usepackage{bm}
\usepackage{multicol}
\usepackage{multirow}
\usepackage{color}
\usepackage{ifpdf}
\usepackage{mdwlist}
\usepackage{caption} 
\usepackage{microtype}

\allowdisplaybreaks[4]

\usepackage{CJK}

\theoremstyle{definition} \newtheorem{remark}{Remark}
\theoremstyle{definition} 
\theoremstyle{definition} \newtheorem{theorem}{Theorem}
\theoremstyle{definition} 
\theoremstyle{assumption} \newtheorem{assumption}{Assumption}
\theoremstyle{definition} \newtheorem{definition}{Definition}
\theoremstyle{definition} 
\theoremstyle{definition} 
\theoremstyle{definition} 
\theoremstyle{definition}

\renewcommand{\theenumi}{\roman{enumi}}

\usepackage{ifpdf}
\ifpdf
  \usepackage{epstopdf}
\fi

\newcommand{\R}{\mathbb{R}}

\definecolor{ttGreen}{rgb}{0.1,0.6,0.2}

\begin{document}

\title{High-Order Adaptive Inverse Optimal Safety Filters For Uncertain Robotic Manipulators}

\author{
Kaixin Lu, Ziliang Lyu, Minghao Xu, Chengqian Zhou, Darong Huang,\\
Marcelo H. Ang Jr, and Haoyong Yu 

\thanks{K. Lu (e-mail: lukaixin@tongji.edu.cn) is with the College of Electronics and Information Engineering, Tongji University, Shanghai, China, and with the Shanghai Institute of Intelligent Science and Technology, National Key Laboratory of Autonomous Intelligent Unmanned Systems, and with Frontiers Science Center for Intelligent Autonomous Systems, Ministry of Education, Beijing, China}

\thanks{Z. Lyu (e-mail: ziliang.lyu@ntu.edu.sg) is with the School of Electrical
and Electronic Engineering, Nanyang Technological University, Singapore.}

\thanks{M. Xu (e-mail: xu\_minghao@u.nus.edu) and Marcelo H. Ang Jr (e-mail: mpeangh@nus.edu.sg) are with the Department of Mechanical Engineering, National University of Singapore, Singapore.}

\thanks{C. Zhou (e-mail: c.zhou@yzu.edu.cn) is with the College of Information and Artificial Intelligence, Yangzhou University, Yangzhou, China.}

\thanks{D. Huang (e-mail: hdr\_ele@tongji.edu.cn) and H. Yu (\emph{Corresponding Author}, e-mail: bieyhy@nus.edu.sg) are with the Department of Biomedical Engineering, National University of Singapore, Singapore, and also with National University of Singapore (Suzhou) Research Institute, Suzhou, China.}

}

\maketitle

\begin{abstract}                          
In this paper, we propose a high-order adaptive inverse optimal safety filter for robotic manipulators with parametric uncertainties and input uncertainties. While the existing literature mainly focuses on model uncertainties, addressing input uncertainties poses a notably more challenging scenario, as the resulting control gain is unknown and it is unclear how large the safety filters must be to override the unsafe actions via a quadratic program. We overcome this challenge by exploiting the \emph{gain margin} of inverse optimality. Specifically, we formulate the safety filter design problem as a zero-sum two-player differential game, where the two players are the safety filter and parameter estimation error. We solve the game problem in an \emph{inverse} manner. To make the game meaningful, it is necessary to decouple the control, learning and safety designs. To this end, we propose an adaptive modular design method with an $x$-swapping identifier for manipulators, which allows considerable freedom in selecting an estimator best suited to the task at hand. We provide provable guarantees for the gain margin of inverse optimal safety filters. The gain margin is useful, as it can cope with input uncertainties, which, to the best of our knowledge, cannot be addressed by current safety filters. The proposed methods are validated on simulations and hardware experiments on a Franka Research 3 robotic manipulator.
\end{abstract}


\section{Introduction}
Robotic manipulators are increasingly deployed in safety-critical environments, including collaborative assembly lines, surgical assistance systems, and rehabilitation devices (e.g., \cite{xiaowei_tro}). In these settings, safety is as important as task performance, since safety violations may cause equipment damage or even harm to human operators. Among existing safety-critical control approaches, control barrier functions (CBFs) have emerged as a systematic tool for verifying safety  \cite{prajna2005necessity,wieland2007constructive}. By embedding CBF constraints into a quadratic program (QP) \cite{ames2016control}, CBF-QP-based methods guarantee safety in real time by minimally modifying the nominal control input when safety and control objectives are in conflict. This method can enforce safety while preserving the control performance as much as possible, and has been applied to multi-robot coordination \cite{wang2017safety} and robotic manipulators \cite{xiaowei_tro}.

Robotic operations are often accompanied by uncertainties, especially during the early stages of manipulator development and deployment. At this stage, the robot dynamics are often poorly identified, highly uncertain, or even completely unknown, making safety enforcement both critical and difficult. Ensuring safety in uncertain environments remains a challenge for robots, as CBF-QP-based methods rely heavily on accurate models and are difficult to integrate with learning techniques (see \cite{taylor2020adaptive,cohen2022high}). Despite such difficulties, several methods have been proposed to address this problem through disturbance observers \cite{zhou2024robust}, robust safety control \cite{Nguyen_tac_2022}, adaptive modular design \cite{cohen2023modular}, neural learning \cite{zhang_tase2024}, etc. While effective, current methods may have the limitations below: i) they rely on the worst-case uncertainty bounds, which may be conservative; ii) they require solving online multi-constraint QPs; and iii) the learning law is tightly coupled with the safety filter and lacks flexibility. In addition to parametric uncertainties, input uncertainties are often overlooked, even though they are common in practice. For example, cable-driven manipulators often exhibit inertia uncertainties due to cable elasticity and transmission effects, and soft robots exhibit uncertain actuation gains that depend on operating conditions. Such issues are more pronounced in self-built or non-commercial robotic platforms during the prototype stages of system development and testing. When input uncertainties are also considered, it will be very difficult to design a safety filter via QP, as the input gain of the constrained function is uncertain. One might ask

\vspace{0.08cm}
\emph{Is it possible to design a safety filter when there are input uncertainties in manipulators?}
\vspace{0.08cm}

Here, we provide an affirmative answer by using the \emph{gain margin} of inverse optimality. Inverse optimal control theory was originally proposed by Kalman in 1964 \cite{kalman1964linear}. In contrast to optimal control, which gives a cost first and then seeks a control law that optimizes it, inverse optimal control solves the converse problem: finding a cost for which a given control law is optimal. Compared with optimal controllers, inverse optimal controllers have two main advantages:
i) optimality can be achieved without solving the Hamilton-Jacobi-Isaacs (HJI) equation, a nonlinear partial differential equation that is extremely difficult to solve; and
ii) inverse optimal controllers have strong robustness against input uncertainties. The first advantage is an inherent feature of inverse optimal control. The second was shown in \cite{krstic1998inverse}, and is referred to as gain margin.

Above observations motivate us to design an inverse optimal safety filter for uncertain robotic manipulators. Recently, in \cite{krstic2023inverse}, an inverse optimal safety filter was proposed for nonlinear systems. Compared to the mainstream safety filters based on CBF-QP methods (e.g., \cite{wang2017safety,ames2016control}), inverse optimal safety filters are optimal in both a pointwise and infinite-horizon sense, and can double the antidamping of the CBF, thereby enhancing safety. However, current inverse optimal safety filters cannot be directly extended to uncertain robotic systems for the following reasons: i) they are designed for one-relative-degree safety constraints, whereas robotic manipulators typically involve high-relative-degree safety constraints\footnote{The safety function must be differentiated multiple times before the control input appears.}; ii) they do not consider parametric uncertainties; and iii) provable guarantee for the gain margin regarding safety has not yet been provided. More precisely, it remains an open question whether high-order inverse optimal safety filters possess gain margin.

To solve above issues, in this work, a \emph{high-order adaptive inverse optimal safety filter} is proposed for uncertain robotic manipulators. The considered uncertainties consist of two parts: parametric uncertainties and input uncertainties. We formulate the safety control problem as a zero-sum two-player differential game problem. In this game, our objective for two inputs (i.e., players): the safety filter and parameter estimation error, is to keep them small. But these two inputs have opposing objectives in terms of safety, the former one aims to maintain safety, while the latter one aims to erode it. We do not solve this game by computing the Nash equilibrium but handle it as an \emph{inverse} problem: all the penalties in the cost and the controller are up to the designer to choose. To make the game meaningful, it is necessary to decouple the control, learning and safety designs. To this end, we propose an adaptive modular design method with an $x$-swapping identifier for robotic manipulators. Furthermore, we provide a rigorous proof of the gain margin of inverse optimal safety filters. The gain margin can cope with input uncertainties of manipulators, which, to the best of our knowledge, remains unaddressed currently.

The contributions of this work are summarized as follows.
\begin{itemize}
    \item A high-order adaptive inverse optimal safety filter is proposed for the first time. This filter is both pointwise and infinite-horizon optimal, and can double safety without compromising nominal control performance. Moreover, it can explicitly quantify the influence of parameter estimation errors on safety.

    \item We propose an adaptive modular design method with an $x$-swapping identifier for manipulators. This method decouples the control, learning and safety designs, which allows considerable freedom in selecting an estimator best suited to the task at hand.

    \item We provide provable guarantees for the gain margin of inverse optimal safety filters. The gain margin property is very useful, as it can deal with input uncertainties in manipulators, especially beneficial for those self-built, non-commercial, and not fully developed robots.
\end{itemize}

The rest of this paper is organized as follows. Preliminaries and problem formulation are given in Section II. In Section III, we present the safety design. In Section IV, we present the control and learning designs, in which any input-to-state stable (ISS) controller can be integrated with any parameter estimator. Simulations and experiments are carried out in Section V. Conclusions are given in Section VI.

\section{Preliminaries and problem formulation}

\subsection{Notations}
In this paper, `$\circ$' denotes the composition operator, i.e., $f\circ g(s)=f(g(s))$. For a real number $x\in\mathbb R$, $|x|$ denotes the absolute value of $x$; for a vector $x\in\mathbb R^n$, $|x|$ denotes the Euclidean norm of $x$. For a closed set $\mathcal C$ and any $x$ in Euclidean space, $|x|_{\mathcal C}=\inf_{s\in \mathcal C}|x-s|$ denotes the point-to-set distance from $x$ to the set $\mathcal C$. $L_\infty^m$ denotes the set of essentially bounded measurable functions $u:\mathbb R_{\geq0}\rightarrow\mathbb R^m$. For any $u\in L_\infty^m$, the $L_\infty$ norm of $u$ is denoted by $||u||=\sup \{|u(t)|,\; t\geq0\}$. A function $\gamma: \mathbb R_{\geq0}\rightarrow\mathbb R_{\geq0}$ is of class $K$ ($\gamma\in K$), if it is strictly increasing and $\gamma(0)=0$; $\gamma$ is of class $K_\infty$ ($\gamma\in K_\infty$) if $\gamma\in K$ and in addition, $\lim_{s\rightarrow+\infty}\gamma(s)=+\infty$. A function $\beta:\mathbb R_{\geq0}\times\mathbb R_{\geq0}\rightarrow\mathbb R_{\geq0}$ is of class $KL$ ($\beta\in KL$), if for each fixed $t$, the mapping $s\mapsto\beta(s,t)$ is of class $K$, and for each fixed $s\geq0$, $t\mapsto\beta(s,t)$ is decreasing to zero as $t\rightarrow\infty$. A continuous function $\gamma:\mathbb R\rightarrow\mathbb R$ is of extended class $K$ ($\gamma\in EK$) if it is strictly increasing and $\gamma(0)=0$; $\gamma$ is of extended class $K_\infty$ ($\gamma\in EK_\infty$) if $\gamma\in EK$ and in addition, $\lim_{s\rightarrow-\infty}\gamma(s)=-\infty$ and $\lim_{s\rightarrow+\infty}\gamma(s)=+\infty$.

\subsection{Background}
Consider a nonlinear system
\begin{align}\label{sys_fxgu}
    \dot{x} = f(x) + g(x)(u + d), \quad x_0=x(0)
\end{align}
where $x\in\mathbb R^n$ is the state, $u\in\mathbb R^m$ is the control input and $d\in L_\infty^m$ is the disturbance. $f(x)$ and $g(x)$ are locally Lipschitz continuous. Let $h:\mathbb R^n\rightarrow \mathbb R$ be a $C^r$ function. We define
\begin{align}\label{psi}
  \psi_0(x) = h(x),
  \quad
  \psi_k(x) = \dot{\psi}_{k-1}(x) + \alpha_k\circ\psi_{k-1}(x)
\end{align}
where $k=1,...,r$ and $\alpha_k:\mathbb R\rightarrow \mathbb R$ is a $C^{r-k}$ $EK_\infty$ function, and define the sets associating with (\ref{psi})
\begin{align}
    \mathcal C_{k-1} & = \{x\in\mathbb R^n: \psi_{k-1}(x)\geq0\}, \;\;
    \mathcal C = \cap_{k=1}^r\mathcal C_{k-1}
    \label{setC0}
    \\
    \mathcal C_d & = \{x\in \mathbb R^n: \psi_{k-1}(x) + \eta(||d||)\geq0 \},
    \;\;
    \eta\in K_\infty
\end{align}

\begin{definition}[Invariance \cite{blanchini2008set}]
The set $\mathcal C$ is \emph{robustly forward invariant} for (\ref{sys_fxgu}) if for any $x_0\in\mathcal C$, then $x(t)\in\mathcal C$ for all $t\geq0$. Additionally, $\mathcal{C}$ is \emph{forward invariant} if $d \equiv 0$.
\end{definition}

\begin{definition}[ISSf \cite{kolathaya2018input}]
System (\ref{sys_fxgu}) is \emph{input-to-state safe} (ISSf) on $\mathcal C$ if for any $x_0\in\mathcal C_d$, then $x(t)\in\mathcal C_d$ for all $t\geq0$.
\end{definition}

\begin{definition}[ISS \cite{sontag1995characterizations}]
System (\ref{sys_fxgu}) is input-to-state stable (ISS), if there exist functions $\eta_1\in KL$ and $\gamma\in K_\infty$ such that for all $x_0\in\mathbb R^n$, $d\in L_\infty^m$ and $t\geq0$, $|x(t)| \leq \eta_1(|x_0|,t) + \gamma(||d||)$.
\end{definition}

\begin{definition}[Relative degree \cite{khalil2002control}]
A $C^r$ function $h(x)$ is said to have a relative degree $r\in \mathbb N$ for (\ref{sys_fxgu}) with respect to $u$ on $\mathcal D\subseteq \mathbb R^n$, if: i) $L_gL_f^kh(x)=0$ for all $k=0,1,...,r-2$ and $x\in\mathbb R^n$; ii) $L_gL_f^{r-1}h(x)\neq0$ for all $x\in\mathcal D$.
\end{definition}

\begin{definition}[CBF \cite{tan2021high}]
A $C^r$ function $h(x)$ is a \emph{control barrier function} (CBF) of relative degree $r$ for (\ref{sys_fxgu}) if there exist an open set $\mathcal D$ with $\mathcal C\subset\mathcal D\subseteq\mathbb R^n$ and $\alpha_1,...,\alpha_r\in EK_\infty$ such that for all $x\in \mathcal D$,
\begin{align}\label{d4_sup}
    \sup_{u\in\mathbb R^m}\big\{L_f\psi_{r-1}(x)
    + L_g\psi_{r-1}(x)u \big\}
    \geq
    - \alpha_r\circ\psi_{r-1}(x)
\end{align}
\end{definition}

\begin{definition}[ISSf-CBF \cite{lyu_tac}]
A $C^r$ function $h(x)$ is an \emph{input-to-state safe control barrier function} (ISSf-CBF) of relative degree $r$ for (\ref{sys_fxgu}) if there exist an open set $\mathcal D$ with $\mathcal C\subset\mathcal D\subseteq\mathbb R^n$, $\alpha_1,...,\alpha_r\in EK_\infty$ and $\gamma\in K_\infty$ such that for all $x\in \mathcal D$ and $d\in L_\infty^m$,
\begin{align}\label{suppsi_ru}
     \sup_{u\in\mathbb R^m}\big\{L_f\psi_{r-1}(x)
    & + L_g\psi_{r-1}(x)(u+d) \big\}
    \nonumber \\
    &
    \geq
    - \alpha_r\circ\psi_{r-1}(x)
    - \gamma(|d|)
\end{align}
\end{definition}

\subsection{Problem Formulation}
Consider an $n$-link robotic manipulator modeled as follows
\begin{align}\label{sys_ro}
    M(q)\ddot{q} + C(q,\dot{q})\dot{q} + D\dot{q} + G(q) = u
\end{align}
where $q\in\mathbb R^n$ is the joint position and $u\in\mathbb R^n$ is the control torque. $M(q)\in\mathbb R^{n\times n}$ is the inertia matrix, $C(q,\dot{q})\in\mathbb R^{n\times n}$ is the centripetal and Coriolis force matrix, $D\dot{q}\in\mathbb R^n$ and $G(q)\in\mathbb R^n$ are the friction torque and gravitational torque, respectively.

\noindent
\emph{Property 1.} The nonlinear dynamics on the left side of (\ref{sys_ro}) can be linearly parameterized, i.e.,
\begin{align}\label{lin_para}
    C(q,\dot{q})\dot{q} + D\dot{q} + G(q) = \rho(q,\dot{q})\theta
\end{align}
where $\rho(q,\dot{q})\in \mathbb R^{n\times p}$ is a known matrix-valued function and $\theta\in\mathbb R^p$ is an unknown parameter vector. $M(q)$ is a known symmetric and positive-definite matrix.

\medskip
\noindent
\textbf{Problem 1.} The considered uncertainties consist of two parts: the unknown parameter $\theta$ and an unknown input gain $\kappa>0$, i.e., the torque actually applied to the joints is $\kappa u$. Let $x=[q^T,\dot{q}^T]^T$, $\hat{\theta}$ be the estimate of $\theta$ and $\tilde{\theta}=\theta-\hat{\theta}$ be the estimation error.  Given a constraint function $h(x)$, our objective is designing a nominal feedback control $u_0(x,\hat{\theta})$, $\dot{\hat{\theta}}=\tau(x,\hat{\theta})$ and an adaptive inverse optimal safety filter $u(x,\hat{\theta},u_0)-u_0$ for (\ref{sys_ro}) such that the closed-loop system is ISSf with respect to $\tilde{\theta}$. Besides, the safety filter is still valid for a range of $\kappa$ without redesign.

Although model uncertainties have been considered in related safe robot control methods, uncertainties in the input channel are often neglected, even though it is widely seen in practice. When input uncertainties are considered (e.g., $M(q)$ has uncertainties), current CBF-QP-based methods may not be applicable. We use the following example to illustrate.

\medskip
\noindent
\textbf{Motivated Example.} Consider the robotic manipulator (\ref{sys_ro}) with input uncertainties $\kappa$, where $\kappa>0$ is a constant. We require the output position $q(t)\geq\delta$ all the time, where $\delta>0$. Let $x=[q^T,\dot{q}^T]^T$ and $h(x)=q-\delta$. By the definition in (\ref{psi}), choose $\psi_1(x)=\dot{h}(x)+h(x)=\dot{q}+q-\delta$, with $\alpha_1, \alpha_2$ chosen as the identity functions. In order to ensure safety, by (\ref{d4_sup}), we need to ensure
\begin{align}\label{mo_ex}
    \underbrace{\dot{q} -M(q)^{-1}\rho(q,\dot{q})\theta}_{L_f\psi_1(x)}  + \underbrace{M(q)^{-1}\kappa}_{L_g\psi_1(x)} u\geq-\psi_1(x)
\end{align}
Note that $L_g\psi_1(x)$ is unknown due to uncertainty $\kappa$. Thus, we cannot design a CBF-QP-based safety filter to ensure (\ref{mo_ex}).

\medskip
\noindent
\textbf{Motivations.} During the early stages of robotic manipulator development, especially for self-built or non-commercial robotic platforms, the system dynamics may be poorly identified or even completely unknown. In such situations,  deploying a control or testing algorithm is difficult and may lead to unsafe behaviors, potentially resulting in hardware damage and injury to humans.

Thus, it is highly desirable to develop an adaptive safety filter that can handle uncertainties in robotic manipulators, including parametric and input uncertainties. Meanwhile, a modular framework that decouples control, learning and safety designs will allow engineers to select the most suitable algorithm for each design according to different tasks, making the design attractive for real-world robotic applications.

\section{High-order adaptive inverse optimal safety filter}

In this section, we introduce a high-order adaptive inverse optimal safety filter and present a systematic approach to its design. We are unconcerned with stability in this section.

Consider a nonlinear system
\begin{align}\label{sys_x}
  \dot{x} = f(x) + F(x)\theta + g(x)u
\end{align}
where the state $x\in \mathbb R^n$ and the control input $u\in \mathbb R^m$. $\theta\in \mathbb R^p$ is an unknown constant parameter vector. The functions $f(x)$, $F(x)$ and $g(x)$ are smooth.

By denoting $\hat{\theta}$ as the estimate of $\theta$ and denoting $\tilde{\theta}=\theta-\hat{\theta}$ as the estimation error, we rewrite system (\ref{sys_x}) as
\begin{align}\label{sys_x_re}
  \dot{x} = f(x) + F(x)\hat{\theta} + g(x)u_0 + F(x)\tilde{\theta} + g(x)(u-u_0)
\end{align}
where $u_0(x,\hat{\theta})$ is a nominal control law.

Suppose that there exists a nominal feedback control $u=u_0(x,\hat{\theta})$ and $\dot{\hat{\theta}}=\tau(x,\hat{\theta})$ for (\ref{sys_x}) such that under the controller $u_0$, system (\ref{sys_x}) is ISS with respect to the parameter estimation error $\tilde{\theta}$ and moreover, under the adaptive learning law $\dot{\hat{\theta}}=\tau(x,\hat{\theta})$, $\tilde{\theta}$ is bounded by a constant $\vartheta$, i.e., $\|\tilde{\theta}(t)\|\leq\vartheta$.

\subsection{Definitions of Constraint Sets}

Let $h:\mathbb R^n\rightarrow\mathbb R$ be a $C^r$ function. Define
\begin{align}\label{setC_single}
    \mathcal C_0 = \{x\in\mathbb R^n: h(x)\geq0\}
\end{align}
as the constraint set that we desire to render invariant. With $h$ in (\ref{setC_single}) and $\psi_{k-1}$ for $k=1,...,r$ given in (\ref{psi}), define the set $\mathcal C_{k-1}$ for $k=1,...,r$ associating with the functions $\psi_{k-1}$
\begin{align}
    \mathcal C_{k-1} & = \{x\in\mathbb R^n: \psi_{k-1}(x)\geq0\}, \quad
    \mathcal C = \cap_{k=1}^r\mathcal C_{k-1}
    \label{setC_th1}
\end{align}
We also define the following sequence of functions
\begin{subequations}
\label{eta}
\begin{align}
  \eta_{r-1}(s) & = -\alpha_r^{-1}\big(-\varphi(s)\big)
  \\
  \eta_{k-1}(s) & = -\alpha_{k}^{-1}\circ\alpha_{k+1}^{-1}\circ\cdots
  \circ\alpha_r^{-1}\big(-\varphi(s)\big)
\end{align}
\end{subequations}
where $k=1,...,r-1 $. $\alpha_1,...,\alpha_r$ are defined in (\ref{psi}) and  $\varphi(s)\in K_\infty$ will be given latter. Define the set associating with (\ref{eta})
\begin{subequations}
\label{setD_th1}
\begin{align}
    \mathcal C_{\theta,{k-1}} & = \{x\in \mathbb R^n : \psi_{k-1}(x) + \eta_{k-1}(\vartheta) \geq 0 \}
    \\
    \mathcal C_{\theta} & = \cap_{k=1}^r \mathcal C_{\theta,{k-1}}
\end{align}
\end{subequations}

\begin{assumption}\label{assum:rel:degr}
The function $h(x)$ in (\ref{setC_single}) has relative degree $r\in\mathbb N$ for (\ref{sys_x}) with respect to both $u$ and $\theta$ on $\R^n$.
\end{assumption}

Assumption \ref{assum:rel:degr} implies that both $u$ and $\theta$ only appear when taking the $r$th-order derivative of $h$, which is similar to the assumption that  the uncertain parameters are matched.

\subsection{Zero-Sum Two-Player Optimization Problem}

In system (\ref{sys_x_re}) (equivalent to system (\ref{sys_x})), there are two inputs $u-u_0$ and $\tilde{\theta}$. Motivated by \cite{krstic2023inverse}, we formulate the safety filter design problem as a differential game in a noncooperative sense. In this game, our objective for both the control $u-u_0$ and estimation error  $\tilde{\theta}$ is to keep them small. But the two inputs have opposing objectives in terms of safety: $u-u_0$ aims to increase $\psi_{r-1}(x)$ (i.e., maintaining safety), while $\tilde{\theta}$ aims to reduce $\psi_{r-1}(x)$ (i.e., eroding safety), potentially driving it negative. Now we formulate the following zero-sum two-player optimization problem:
\begin{align}\label{Ju_zerosum}
  &\sup_{u-u_0\in\mathcal{U}} \inf_{\tilde{\theta}\in\Omega_\theta}\Big\{\lim_{t\rightarrow\infty}
  \Big[2\beta\psi_{r-1}\big(x(t)\big)
  +\int_{0}^{t}\Big(
  l(x,\hat{\theta},u_0)
  \nonumber \\
  &
  -(u-u_0)^TR_2(x,\hat{\theta},u_0)(u-u_0)
  + \beta\lambda\gamma\Big(\frac{|\tilde{\theta}|}{\lambda}\Big)
  \Big)d\tau
  \Big]
  \Big\}
\end{align}
where $\mathcal{U}$ and $\Omega_\theta$ are the sets of all possible $u$ and $\tilde{\theta}$, respectively. In this problem, $\beta,\lambda>0$ are constants,  $l(x,\hat{\theta},u_0)$ is a weight on the state $(x,\hat{\theta})$, upper bounded by a class $K_\infty$ function of $\psi_{r-1}$, $R_2(x,\hat{\theta},u_0)=R_2(x,\hat{\theta},u_0)^T>0$ holds for all $x$, $\hat{\theta}$ and $u_0$. $\gamma$ and its derivative $\gamma^\prime$ are class $K_\infty$ functions.

We do not approach the game (\ref{Ju_zerosum}) as a problem of direct determination of a Nash equilibrium but as an \emph{inverse} problem: all the functions $l(x,\hat{\theta},u_0)$, $R_2(x,\hat{\theta},u_0)$, $\gamma$ and parameters $\beta,\lambda$, and the optimal control law $u^*$ are chosen by designers.

Construct an auxiliary system of (\ref{sys_x}) in the following:
\begin{align}\label{sys_au}
  \dot{x} = f(x) & + F(x)\Big[\hat{\theta} - \ell_\gamma(2|L_F\psi_{r-1}|)\frac{(L_F\psi_{r-1}(x))^T}{|L_F\psi_{r-1}|^2}\Big]
  + g(x)u
\end{align}
where  $\gamma, \gamma^\prime\in K_\infty$. $\ell_\gamma$ is a transform: $\ell_\gamma(s) = s(\gamma^\prime)^{-1}(s) - \gamma\circ(\gamma^\prime)^{-1}(s)$, where $(\gamma^\prime)^{-1}(s)$ is the inverse function of $\frac{d\gamma(s)}{ds}$.

\medskip
In the following Theorem 1, we provide sufficient conditions to solve the differential game problem in (\ref{Ju_zerosum}), which is referred to as \emph{inverse optimal gain assignment problem}.

\begin{theorem}
Consider the auxiliary system (\ref{sys_au}) with the safety constraints given by the set $\mathcal C_0$ in (\ref{setC_single}). Let $\mathcal C$ and $\mathcal C_\theta$ be the sets given in (\ref{setC_th1}) and (\ref{setD_th1}). Suppose that for a given nominal control law $u_0(x,\hat{\theta})$ of system (\ref{sys_x}), there exists a matrix-valued function $R_2(x,\hat{\theta},u_0)=R_2(x,\hat{\theta},u_0)^T>0$ such that the control law of the form
\begin{align}\label{u_th1}
    u = u_0 + \bar{u}(x,\hat{\theta},u_0) = u_0 + R_2(x,\hat{\theta},u_0)^{-1}(L_g\psi_{r-1})^T
\end{align}
ensures that the set $\mathcal C$ is forward invariant for system (\ref{sys_au}) with respect to the CBF candidate (\ref{setC_single}) in the sense that
\begin{align}\label{lx_leq}
     L_f\psi_{r-1} & + L_F\psi_{r-1}\hat{\theta}
    -\ell_\gamma(2|L_F\psi_{r-1}|)
    + L_g\psi_{r-1}u_0
    \nonumber \\
    &
    + L_g\psi_{r-1}R_2^{-1}(L_g\psi_{r-1})^T
    \geq -\alpha_r\circ\psi_{r-1}(x)
\end{align}
holds. Then by
\begin{align}\label{u_op}
  u = u_0 + \bar{u}^*(x,\hat{\theta},u_0)
    = u_0 + \beta R_2(x,\hat{\theta},u_0)^{-1}(L_g\psi_{r-1})^T
\end{align}
where $\beta\geq2$, the following results hold:
\begin{enumerate}
 \item[i)] The cost functional
 \begin{align}\label{Ju}
   J(u-u_0) & = \inf_{\tilde{\theta}\in\Omega_\theta}\Big\{\lim_{t\rightarrow\infty}
  \Big[2\beta\psi_{r-1}\big(x(t)\big)
  +\int_{0}^{t}\Big(
  l(x,\hat{\theta},u_0)
  \nonumber \\
  &
  -(u-u_0)^TR_2(u-u_0)
  + \beta\lambda\gamma\Big(\frac{|\tilde{\theta}|}{\lambda}\Big)
  \Big)d\tau
  \Big]
  \Big\}
\end{align}
is maximized, where $0<\lambda\leq2$ and
\begin{align}\label{lx}
  l(x,\hat{\theta},u_0)
  & = -2\beta[
    L_f\psi_{r-1} + L_F\psi_{r-1}\hat{\theta}
    -\ell_\gamma(2|L_F\psi_{r-1}|)
    \nonumber \\
    & \quad
    + L_g\psi_{r-1}u_0
    + L_g\psi_{r-1}R_2^{-1}(L_g\psi_{r-1})^T
      ]
  \nonumber \\
  & \quad
  -\beta(2-\lambda)\ell_\gamma(2|L_F\psi_{r-1}|)
  \nonumber \\
  & \quad
  -\beta(\beta-2)L_g\psi_{r-1} R_2^{-1}(L_g\psi_{r-1})^T
  \nonumber \\
  & \leq 2\beta\alpha_r(\psi_{r-1}(x))
\end{align}

    \item[ii)] System (\ref{sys_x}) is ISSf on $\mathcal C_0$ and the set $\mathcal C_\theta$ is robustly forward invariant.
    \item[iii)] System (\ref{sys_x}) is uniformly globally asymptotically stable with respect to $\mathcal C_\theta$ if it is forward complete.
\end{enumerate}
\end{theorem}

The proof is given in the appendix.
%

Next, we show the advantage of inverse optimal safety filter.

\subsection{Gain Margin of Inverse Optimal Safety Filter}

Gain margin describes the robustness of a controller against input uncertainties. Compared with pure ISS controllers, inverse optimal ISS controllers possess the advantage of ensuring ISS for closed-loop systems even though there are uncertainties in the input channel \cite{krstic1998inverse}. Here, we show that the inverse optimal safety filters also possess a same property regarding safety, i.e., ensuring ISSf even though there are uncertainties in the input channel.

We say that the filter in (\ref{u_op})  has a gain margin $\Omega_\kappa\subseteq(0,\infty)$ if, for every $\kappa\in\Omega_\kappa$, system
\begin{align}\label{sys_gainmargin}
  \dot{x} = f(x) + F(x)\theta + \kappa g(x)u
\end{align}
under $u=u_0+\bar u^*(x,\hat\theta,u_0)$ is ISSf on $\mathcal{C}_0$ with respect to $\tilde\theta$.

\begin{theorem}
Suppose that the filter in (\ref{u_op}) is an inverse optimal safety filter for (\ref{sys_x}) with respect to the cost functional (\ref{Ju}). Let
\begin{equation*}
\mathcal{N}=\{(x,\hat\theta)\in\mathbb{R}^n\times\mathbb{R}^p:\ \psi_{r-1}(x)\le0,\ |\theta-\hat\theta|\le\vartheta\}.
\end{equation*}
Then the filter in (\ref{u_op}) has the gain margin
\begin{itemize}
\setlength{\itemsep}{3pt}
\setlength{\parsep}{0pt}
\item[i)] $[1/2,\infty)$, if $L_f\psi_{r-1}+L_F\psi_{r-1}\hat\theta\le0$ and $L_g\psi_{r-1}u_0\le0$ for all $(x,\hat\theta)\in\mathcal{N}$;

\item[ii)] $[1,\infty)$, if $L_f\psi_{r-1}+L_F\psi_{r-1}\hat\theta\le0$ and $L_g\psi_{r-1}u_0\ge0$ for all $(x,\hat\theta)\in\mathcal{N}$;

\item[iii)] $(0,1]$, if $L_f\psi_{r-1}+L_F\psi_{r-1}\hat\theta\ge0$ and $L_g\psi_{r-1}u_0\le0$ for all $(x,\hat\theta)\in\mathcal{N}$;

\item[iv)] $(0,\infty)$, if $L_f\psi_{r-1}+L_F\psi_{r-1}\hat\theta\ge0$ and $L_g\psi_{r-1}u_0\ge0$ for all $(x,\hat\theta)\in\mathcal{N}$.
\end{itemize}
\end{theorem}
The proof is given in the appendix.

In Theorem 1, we show that if we can design a safe controller of the form (\ref{u_th1}) for auxiliary system (\ref{sys_au}), then we can directly design an inverse optimal safety filter for system (\ref{sys_x}). Next we show how to design a safe controller of the form (\ref{u_th1}) via a QP-based method.

\subsection{Design of Inverse Optimal Safety Filter}
Introduce the QP problem for auxiliary system (\ref{sys_au})
\begin{align}\label{qp}
    u_{QP} & = \arg\min_{v\in\mathbb R^m} |v|^2, \;\;
    \textup{s.t.} \;\; \omega(x,\hat{\theta},u_0) + L_g\psi_{r-1}v \geq 0
\end{align}
where $\omega(x,\hat{\theta},u_0) = L_f\psi_{r-1} + L_F\psi_{r-1}\hat{\theta}
   - \ell_\gamma(2|L_F\psi_{r-1}|) + L_g\psi_{r-1}u_0
   + \alpha_r\circ\psi_{r-1}(x)$.
The well-known explicit solution to (\ref{qp}) is \cite{freeman1996inverse}
\begin{align}\label{explicit_solution}
    u_{QP} = \left\{
    \begin{array}{rll}
     0, \;\; \omega(x,\hat{\theta},u_0)\geq0 \\
     -\dfrac{\omega(x,\hat{\theta},u_0)}{|L_g\psi_{r-1}|^2}(L_g\psi_{r-1})^T, \;\; \omega(x,\hat{\theta},u_0)<0
    \end{array} \right.
\end{align}

\begin{theorem}
With $u_{QP}$ given in (\ref{explicit_solution}), the control law
\begin{align}\label{inverse_u_qp}
    u = u_0 + \beta u_{QP}, \quad \beta\geq2
\end{align}
renders system (\ref{sys_x}) ISSf with respect to the ISSf-CBF $h(x)$ in (\ref{setC_single}) and is inverse optimal by maximizing the cost functional (\ref{Ju}), in which
\begin{align}
R_2(x,\hat\theta,u_0)=
\frac{|L_g\psi_{r-1}|^2}{\max\{0,-\omega(x,\hat\theta,u_0)\}}>0
\end{align}
\end{theorem}

The proof is given in the appendix.

In Theorem~3, $R_2$ is infinite when $\omega(x,\hat\theta,u_0)\ge0$.
In this case, $u_0$ renders the auxiliary system (\ref{sys_au}) safe on its own, and the safety filter does not modify the nominal control, i.e., $u=u_0$. When $\omega(x,\hat\theta,u_0)<0$, Assumption~1 ensures that $L_g\psi_{r-1}(x)\neq0$. Hence, $R_2$ never vanishes, and the modification $u-u_0$ of the nominal control is penalized for all $x$.

\begin{remark}
Compared with current inverse optimal safety filters \cite{krstic2023inverse}, the proposed one in (\ref{u_op}) has the following new features: i) it can solve high-relative-degree safety constraints (see Theorem 1); ii) it can deal with parametric uncertainties (see Theorem 1); and iii) provable guarantee of gain margin is provided (see Theorem 2). Note that a recent work introduced the concept of safety margin \cite{lyu2025safety}. Motivated by this result, we develop an adaptive and high-relative-degree version for systems with uncertain dynamics.
\end{remark}

\section{Safe control for uncertain robotic manipulators}

In this section, we develop a nominal controller and a high-order adaptive inverse optimal safety filter for system (\ref{sys_ro}). The nominal controller is constructed via an adaptive modular design with an $x$-swapping identifier, while the safety filter is synthesized based on the results of Section 3.

\subsection{Adaptive Modular Design with $x$-Swapping Identifier}

Revisiting system (\ref{sys_ro}), define $z_1 = q-q_r$ and $z_2 = \dot{q}-\varrho_1-\dot{q}_r$, where $\varrho_1$ is a virtual controller. Then the error dynamics is
\begin{align}\label{ro_error}
    \dot{z}_1 & = z_2 + \varrho_1 + \dot{q}_r - \dot{q}_r
    = z_2 + \varrho_1
    \nonumber \\
    \dot{z}_2 & = M(q)^{-1}u
    - M(q)^{-1}\rho(q,\dot{q})\theta
    - \dot{\varrho}_1
    - \ddot{q}_r
\end{align}
Design $\varrho_1$ and the nominal controller $u=u_0$ as follows
\begin{align}
    \varrho_1 & = -c_1z_1
    \label{varrho1} \\
    u_0 & = M(q)\Big[-z_1 - c_2z_2 + M(q)^{-1}\rho(q,\dot{q})\hat{\theta}
    + \frac{\partial\varrho_1}{\partial q}\dot{q}
    \nonumber \\
    & \quad
    + \frac{\partial\varrho_1}{\partial q_r}\dot{q}_r
    - \varsigma_2\Big|M(q)^{-1}\rho(q,\dot{q})\Big|_F^2z_2
    + \ddot{q}_r\Big]
    \label{u_ro}
\end{align}
where $c_1,c_2,\varsigma_2>0$ are design parameters. Substitute $\varrho_1$ and $u=u_0$ into (\ref{ro_error}). Let $z=[z_1^T,z_2^T]^T$ and differentiate $\frac{1}{2}z^Tz$. Then we have
\begin{align}\label{dz}
    \frac{d}{dt}\Big(\frac{1}{2}z^Tz\Big)
    & \leq -c_0|z|^2+ \frac{1}{4\varsigma_2}|\tilde{\theta}|^2
\end{align}
where $c_0=\min\{c_1,c_2\}$. Inequality (\ref{dz}) implies that system (\ref{sys_ro}) is ISS with respect to $\tilde{\theta}$.

Next, we design the identifier. Denote by $I_n$ the $n\times n$ identity matrix and by $0_{n\times p}$ the $n\times p$ zero matrix. Let $x=[q^T,\dot{q}^T]^T$. System (\ref{sys_ro}) can be written in the form of  (\ref{sys_x}) with $f(x)=[\dot{q}^T,0_{1\times n}]^T$, $F(x)=[0_{p\times n},-(M(q)^{-1}\rho(q,\dot{q}))^T]^T$ and $g(x)=[0_{n\times n},(M(q)^{-1})^T]^T$. We design the $x$-swapping identifier
\begin{align}\label{x_swapping}
    \left\{
    \begin{array}{ll}
    \dot{\Omega} = A(x)\Omega + F(x), & \Omega\in\mathbb R^{2n\times p} \\
    \dot{\Omega}_0 = A(x)(\Omega_0 + x) - f(x) - g(x)u, & \Omega_0\in\mathbb R^{2n}
    \end{array}
    \right.
\end{align}
where $A(x)=A_0-\mu F(x)F(x)^TP$, $A_0$ is Hurwitz, $P=P^T>0$ satisfies $PA_0+A_0^TP=-I_{2n}$, and $\mu>0$ is a constant. Define the prediction error $\epsilon=x+\Omega_0-\Omega\hat{\theta}$. Then $\epsilon=\Omega\tilde{\theta}+\varepsilon$, where $\varepsilon=x+\Omega_0-\Omega\theta$ converges to zero exponentially \cite[Ch.~5]{krstic1995nonlinear}. Design a normalized gradient update law for $\hat{\theta}$ given by
\begin{align}\label{dkappa}
    \dot{\hat{\theta}} = \Gamma\frac{\Omega^T\epsilon}{1 + \upsilon|\Omega|^2_F}
\end{align}
where $\Gamma, \upsilon>0$ are design parameters. By \cite[Ch.~5]{krstic1995nonlinear} and \cite{krstic1995separation}, the identifier ensures $\tilde{\theta}\in\mathcal L_\infty$ and $\epsilon,\dot{\hat{\theta}}\in\mathcal L_2\cap\mathcal L_\infty$. These properties hold for any input $u$, including the input modified by the safety filter. The reason is that, unlike the $z$-swapping identifier, the filters in (\ref{x_swapping}) are driven by the actual input $u$ rather than by the closed-loop error dynamics. Consequently, the identifier is decoupled from both the nominal controller and the safety filter.

\begin{theorem}\label{theorem4}
Consider the closed-loop system consisting of the plant (\ref{sys_ro}), the controller (\ref{u_ro}), the identifier (\ref{x_swapping}) and the update law (\ref{dkappa}). Suppose that $q_r$, $\dot{q}_r$ and $\ddot{q}_r$ are bounded. The following results hold.
\begin{itemize}
\item[i)] All the closed-loop signals are bounded.
\item[ii)] The tracking error converges to zero, i.e., $\lim_{t\to\infty}\big(q(t)-q_r(t)\big)=0$.
\end{itemize}
Moreover, for any input $u$ under which the solution exists, $\tilde{\theta}$ satisfies
\begin{align}\label{theta_bound}
    |\tilde{\theta}(t)|^2\le|\tilde{\theta}(0)|^2+2\Gamma\varepsilon(0)^TP\varepsilon(0),\quad \forall t\ge 0.
\end{align}
\end{theorem}
The proof is in the appendix.

\subsection{Quantification of Uncertainties on Safety}

This subsection quantifies the effects of the parametric and input uncertainties on safety.

\medskip
\textbf{1) Parametric uncertainty.}
The adaptive modular design in Section 4.1 decouples the nominal controller, the identifier and the safety filter. By Theorem 4, the estimation error satisfies $|\tilde{\theta}(t)|\le\vartheta$ for all $t\ge0$, where $\vartheta=|\tilde{\theta}(0)|$ if $\Omega(0)=0$ and $\Omega_0(0)=-x(0)$. By (\ref{eta}), define
\begin{align}\label{h:geq:eta0_pre}
    \eta_0(s)=-\alpha_1^{-1}\circ\alpha_2^{-1}(-\varphi(s)), \quad \varphi(s)=\frac{\lambda}{2}\gamma\Big(\frac{s}{\lambda}\Big)
\end{align}
Then Theorem 1 yields
\begin{align}\label{h:geq:eta0}
    h(x(t)) \geq -\eta_0(\vartheta), \quad \forall t\geq0
\end{align}
for any $x(0)\in\mathcal C$. Inequality (\ref{h:geq:eta0}) gives an explicit bound on the safety violation in terms of the estimation error, where $\vartheta$ is given by (\ref{theta_bound}). This bound is computed before implementation. In particular, no safety violation occurs if $\hat{\theta}(0)=\theta$.

\medskip
\textbf{2) Input uncertainty.} Suppose that the torque actually applied to the joints is $\kappa u$, where $\kappa>0$ is an unknown constant. The true robot dynamics are then given by
\begin{equation*}
M(q)\ddot q + C(q,\dot q)\dot q + D\dot q + G(q) = \kappa u
\end{equation*}
which can be written in the form of (\ref{sys_gainmargin}), i.e.,
\begin{equation*}
\dot x = f(x) + F(x)\theta + \kappa g(x) u
\end{equation*}
The nominal controller (\ref{u_ro}), the identifier (\ref{x_swapping}), the update law (\ref{dkappa}) and the filter (\ref{inverse_u_qp}) are still designed with $\kappa=1$.
\begin{assumption}\label{ass:kappa}
Under the input gain $\kappa$, the parameter estimation error satisfies $|\theta-\hat\theta(t)|\le\vartheta$ for all $t\ge0$, where $\vartheta>0$ is a constant.
\end{assumption}

Assumption~\ref{ass:kappa} is required because the identifier (\ref{x_swapping}) is designed with the nominal input gain. When $\kappa\neq1$, the error $\varepsilon = x+\Omega_0-\Omega\theta$ satisfies
\begin{equation*}
\dot\varepsilon = A(x)\varepsilon + (\kappa-1)g(x)u
\end{equation*}
As a result, $\varepsilon$ is driven by the input $u$ and does not converge to zero. The bound (\ref{theta_bound}) no longer applies in this case. For $\kappa=1$, Assumption~\ref{ass:kappa} holds with $\vartheta$ given by (\ref{theta_bound}).

Let $\mathcal N = \{(x,\hat\theta)\in\mathbb R^{2n}\times\mathbb R^p : \psi_1(x)\le 0,\ |\theta-\hat\theta|\le\vartheta\}$.
\begin{itemize}
\setlength{\itemsep}{3pt}
\setlength{\parsep}{0pt}
\item \emph{Case 1:} $L_f\psi_1 + L_F\psi_1\hat\theta \le 0$ and $L_g\psi_1 u_0 \le 0$ on $\mathcal N$. ISSf holds for any $\kappa\in[1/2,\infty)$.
\item \emph{Case 2:} $L_f\psi_1 + L_F\psi_1\hat\theta \le 0$ and $L_g\psi_1 u_0 \ge 0$ on $\mathcal N$. ISSf holds for any $\kappa\in[1,\infty)$.
\item \emph{Case 3:} $L_f\psi_1 + L_F\psi_1\hat\theta \ge 0$ and $L_g\psi_1 u_0 \le 0$ on $\mathcal N$. ISSf holds for any $\kappa\in(0,1]$.
\item \emph{Case 4:} $L_f\psi_1 + L_F\psi_1\hat\theta \ge 0$ and $L_g\psi_1 u_0 \ge 0$ on $\mathcal N$. ISSf holds for any $\kappa>0$.
\end{itemize}
In all cases, ISSf is preserved without changing the nominal controller, the identifier, the update law or the safety filter.

\section{Simulations and experiments}

In this section, both simulations and hardware experiments are carried out to validate the proposed results.

\subsection{Simulation Studies}
In this example, we consider a one-link manipulator with $M(q)=2$, $\rho(q,\dot{q})=5(\cos(q)+3)$ and $\theta=2.5$. Let $x_1=q$ and $x_2=\dot{q}$. Choose $h(x)=x_1-h_s$ with $h_s=-0.4$, $\alpha_1(s)=\alpha_2(s)=25s$, $\gamma(s)=100s^2$ and $q_r(t)=-\sin(t+\pi/4)$. The design parameters are $c_1=c_2=10$, $\varsigma_2=0.04$, $\mu=0.01$, $\Gamma=0.1$, $\upsilon=0.01$, $\lambda=2$ and $A_0=\begin{bmatrix}-10 & 1\\ -1 & -10\end{bmatrix}$. The initial conditions are $x(0)=[0.2,0]^T$, $\hat{\theta}(0)=0$, $\Omega(0)=0$ and $\Omega_0(0)=-x(0)$. The control objective is to make $q$ track $q_r$ while keeping $h(x)\ge0$ under the unknown parameter $\theta$. Note that $q_r(t)$ enters the unsafe region periodically.

To verify the gain margin, we let the actual input be $\kappa u$, where $\kappa$ ranges from $0.1$ to $40$. The nominal controller, the identifier, the adaptive law and the safety filter are still designed with $\kappa=1$. We compare the QP safety filter $u=u_0+u_{QP}$ and the inverse optimal safety filter $u=u_0+2u_{QP}$.

\begin{figure}[H]
\centering
\includegraphics[width = 0.45\textwidth]{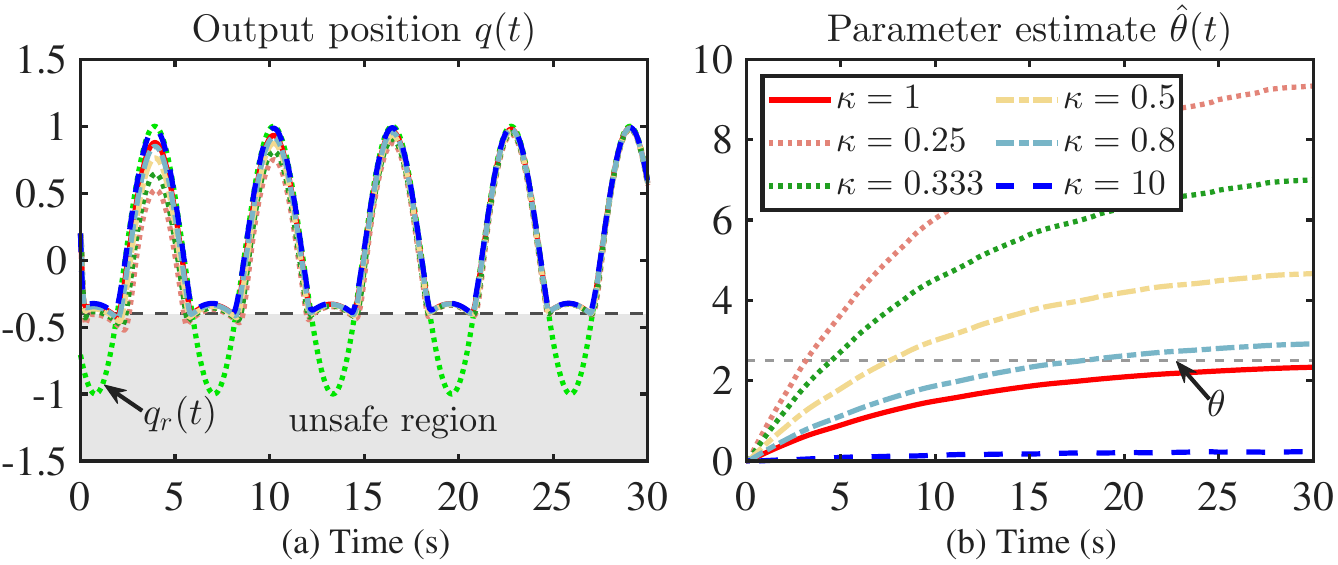}
\caption{Simulation. Output position $q(t)$ and parameter estimate $\hat\theta(t)$ under the inverse optimal safe controller $u=u_0+2u_{QP}$ with different input gains $\kappa$. }\label{figure1_sim_tra}
\end{figure}

\begin{figure}[H]
\centering
\includegraphics[width = 0.45\textwidth]{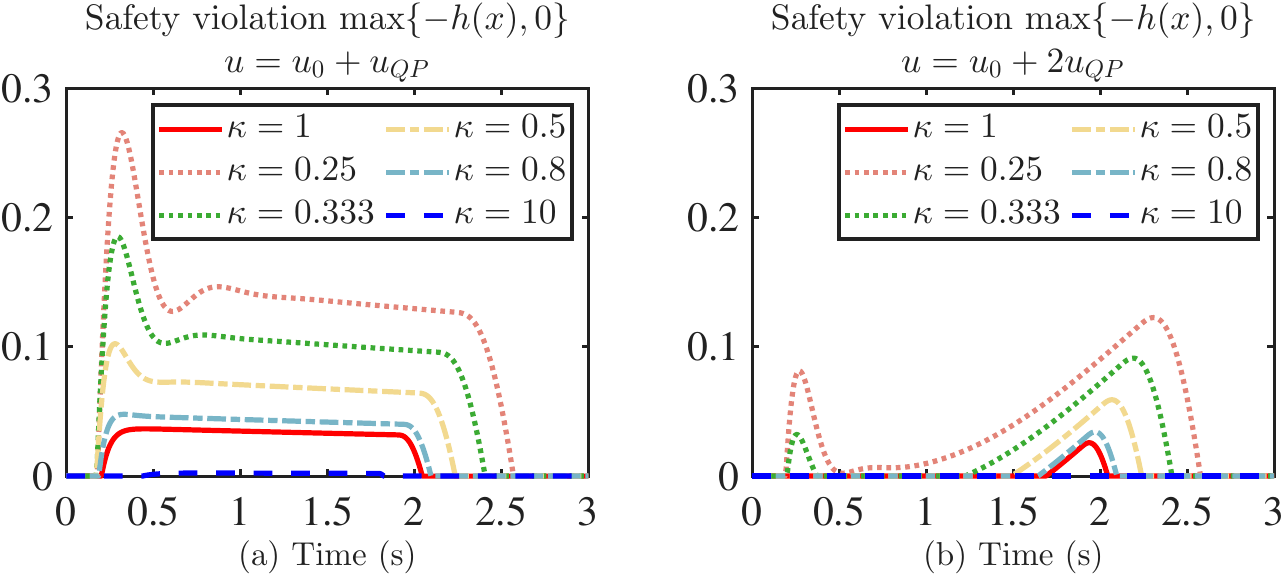}
\caption{Simulation. Safety violation $\max\{-h(x),0\}$ under different safety filters with different input gains $\kappa$. (a) QP safety filter. (b) Inverse optimal safety filter.}\label{figure2_sim_hx}
\end{figure}

\begin{figure}[H]
\centering
\includegraphics[width = 0.45\textwidth]{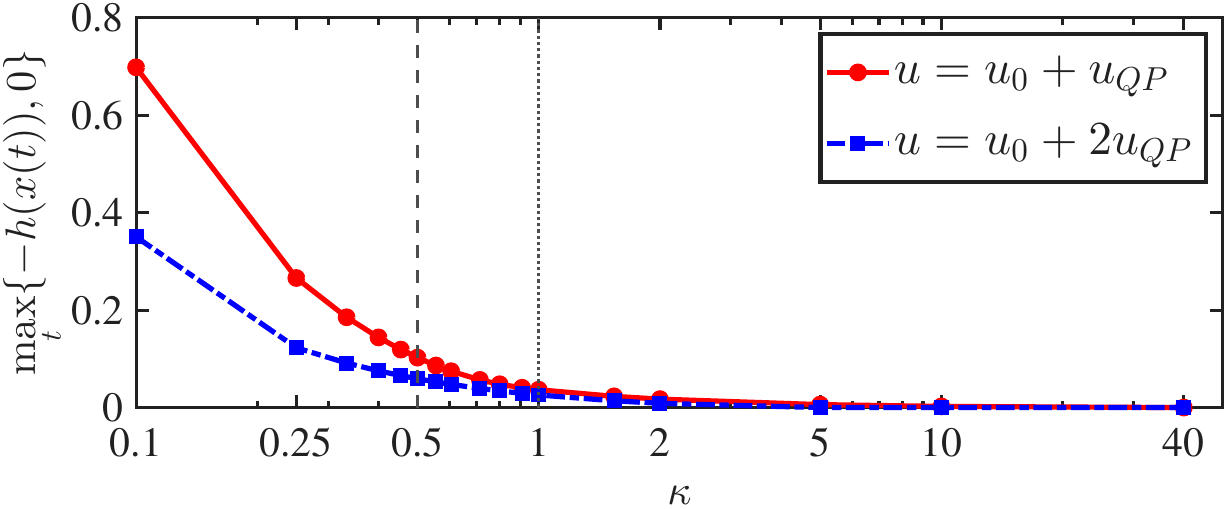}
\caption{Simulation. Maximum safety violation $\max_t\{-h(x(t)),0\}$ versus the input gain $\kappa$ for the QP safety filter and the inverse optimal safety filter. The dashed and dotted vertical lines mark $\kappa=1/2$ and $\kappa=1$, the lower ends of the gain margins in Theorem~2(i) and (ii), respectively.}\label{figure3_sim_sweep}
\end{figure}

Simulation results are shown in Figs.~\ref{figure1_sim_tra}--\ref{figure3_sim_sweep}.
For $\kappa=1$, the safety constraint is slightly violated when $q(t)$ first approaches $h_s$, because $\hat{\theta}$ is still far from $\theta$ at this stage. Since $\vartheta=|\tilde\theta(0)|=2.5$, choosing $\lambda=2$ in \eqref{h:geq:eta0_pre} gives the bound $\eta_0(\vartheta)=0.25$ in \eqref{h:geq:eta0}. The maximum violation under the inverse optimal safety filter is $0.026$, well below this bound. After that, $q(t)$ tracks $q_r(t)$ in the safe region. For different $\kappa$, the output trajectories are shown in Fig.~\ref{figure1_sim_tra}(a). For $\kappa\neq1$, because the design of the identifier is unchanged (i.e., designed for the case without input uncertainty), $\hat\theta(t)$ no longer converges to the true value $\theta$, as shown in Fig.~\ref{figure1_sim_tra}(b).

In this simulation, $|\theta-\hat\theta(t)|\le21$ for all tested $\kappa$. Hence, Assumption~\ref{ass:kappa} holds, and we now validate the gain margin property of the inverse optimal safety filter. For comparison, simulations are also carried out using the QP filter. The results are shown in Figs.~\ref{figure2_sim_hx} and~\ref{figure3_sim_sweep}. In all tests, the safety filter remains unchanged, while $\kappa$ varies from $0.1$ to $40$. For every tested $\kappa$, the safety violation under the inverse optimal safety filter remains bounded, which is consistent with the ISSf property. Moreover, the violation diminishes progressively as the parameter estimate $\hat\theta(t)$ is learned. These results verify that the inverse optimal safety filter remains effective under input uncertainty, without any knowledge of $\kappa$ or any redesign. In comparison with the QP safety filter, the inverse optimal safety filter achieves a smaller maximum violation for all tested $\kappa$, except for $\kappa=40$, where neither filter violates the constraint. In particular, the maximum violation is reduced from $0.27$ to $0.12$ for $\kappa=0.25$ and from $0.70$ to $0.35$ for $\kappa=0.1$. For $\kappa=5$ and $\kappa=10$, the inverse optimal safety filter avoids constraint violation, whereas the QP safety filter does not. Therefore, the inverse optimal safety filter has  stronger robustness against input uncertainty. The reason is that it doubles the QP modification $u_{QP}$, which then provides the gain margin. This improvement is obtained at the expense of a higher control effort.

\begin{figure}
\centering
\includegraphics[width = 0.25\textwidth]{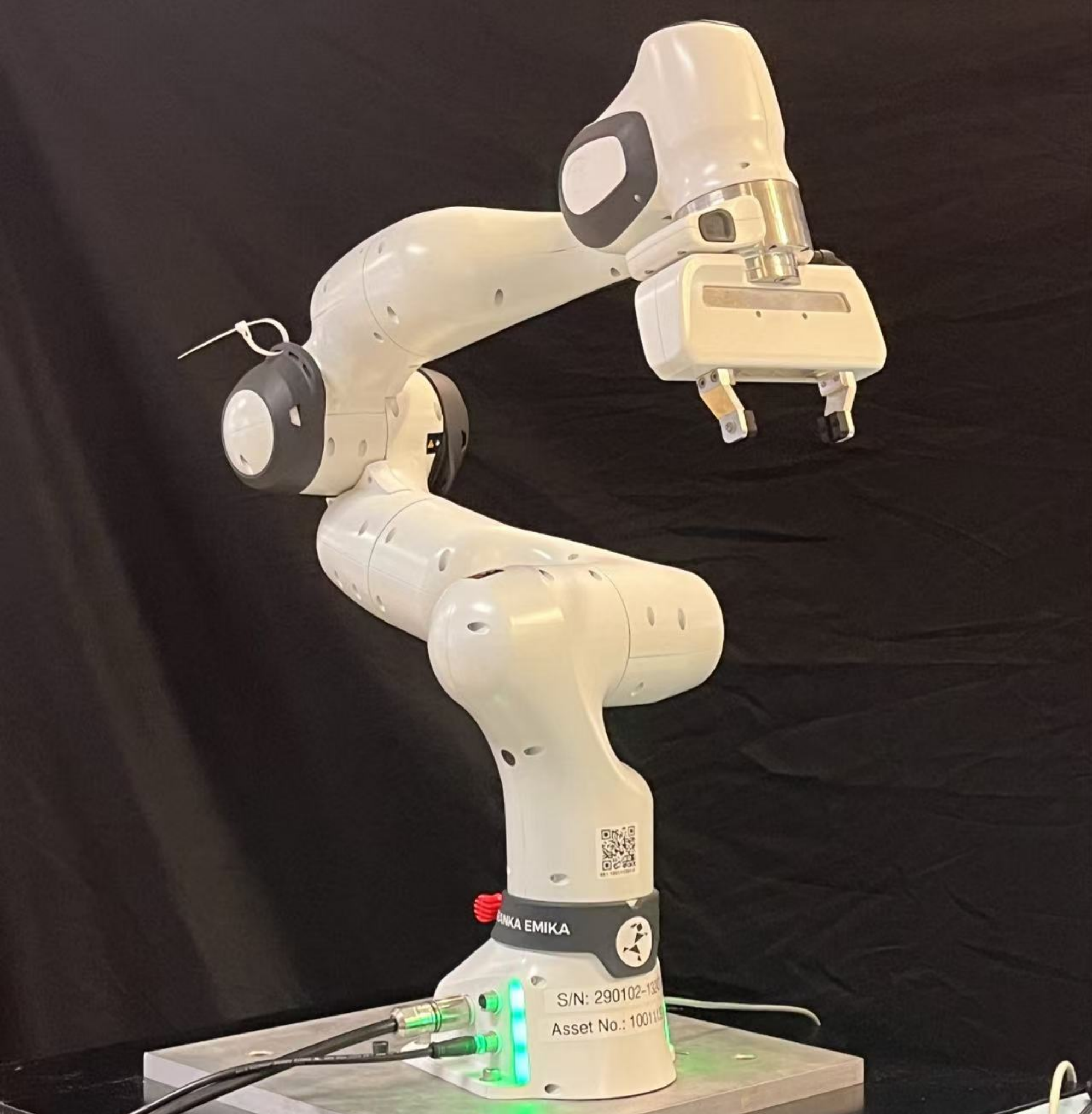}
\caption{Experiment setup.}\label{franka}
\end{figure}

\begin{figure*}[t]
\centering
\includegraphics[width = 0.85\textwidth]{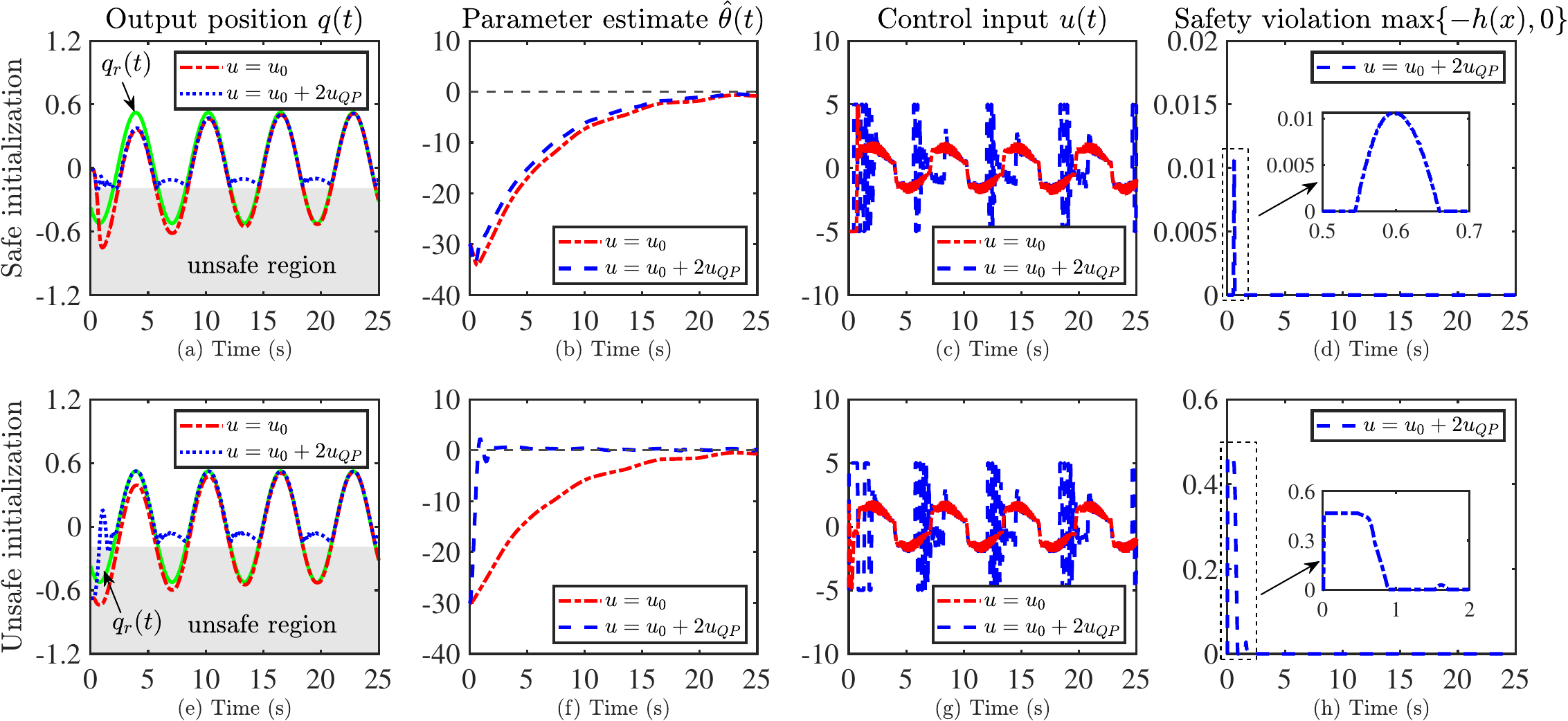}
\caption{Experiment 1. Evolutions of the closed-loop signals under both the nominal controller $u=u_0$ and inverse optimal safety filter $u=u_0+2u_{QP}$ with  safe and unsafe initializations. Safe initialization: (a)-(d). (a) Output position $q(t)$; (b) Parameter estimate $\hat{\theta}(t)$; (c) Control input $u(t)$; (d) Safety violation $\max\{-h(x),0\}$. Unsafe initialization: (e)-(h). (e) Output position $q(t)$; (f) Parameter estimate $\hat{\theta}(t)$; (g) Control input $u(t)$; (h) Safety violation $\max\{-h(x),0\}$. }\label{ex_figure1_tra}
\end{figure*}

\begin{figure*}
    \centering
    \begin{minipage}[b]{0.315\textwidth}\vspace{0pt}
        \centering
        \includegraphics[width=\textwidth]{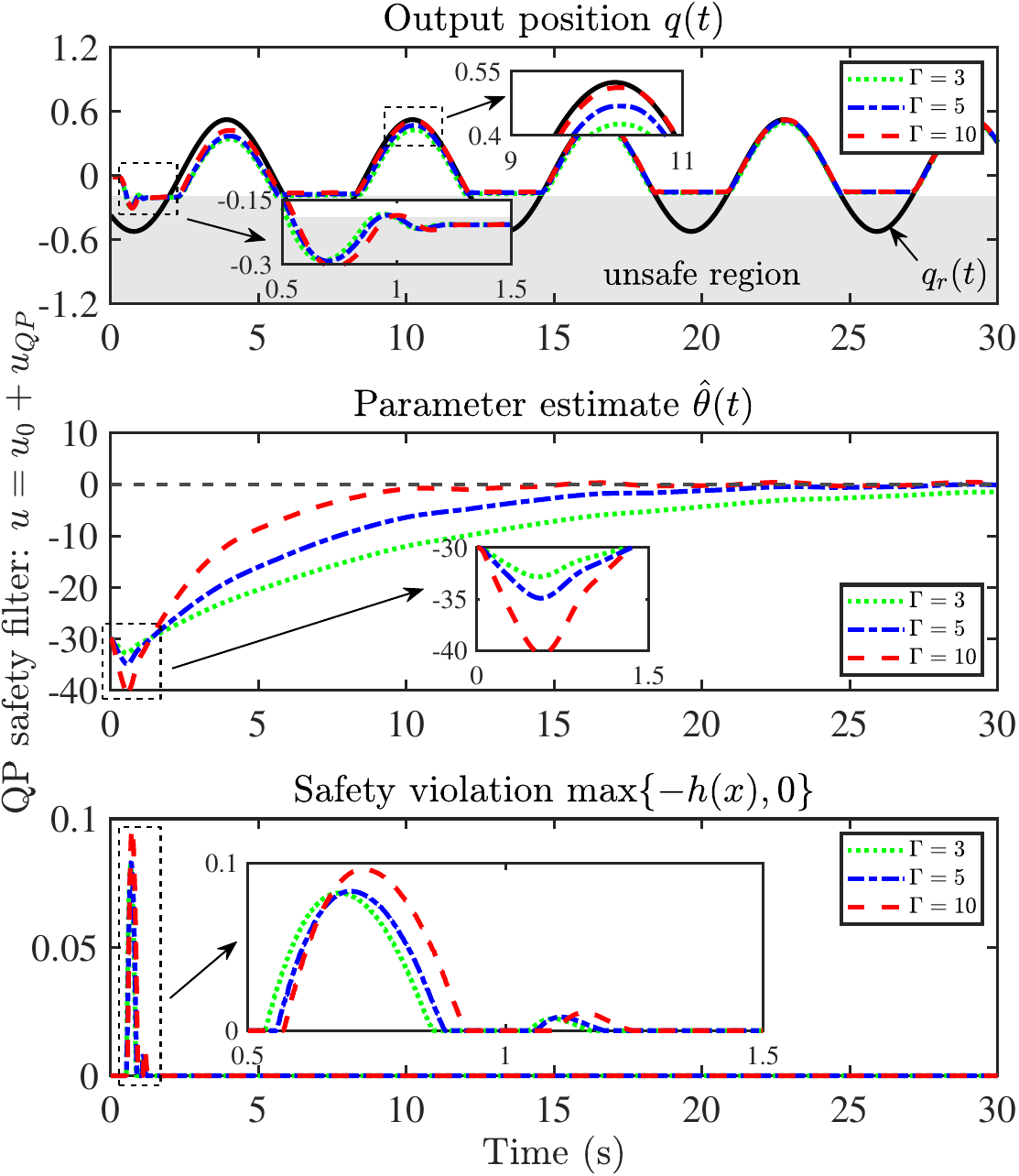}
         \text{\footnotesize{(a)}}
    \end{minipage}
    \hfill
    \begin{minipage}[b]{0.165\textwidth}\vspace{0pt}
        \centering
        \includegraphics[width=\textwidth]{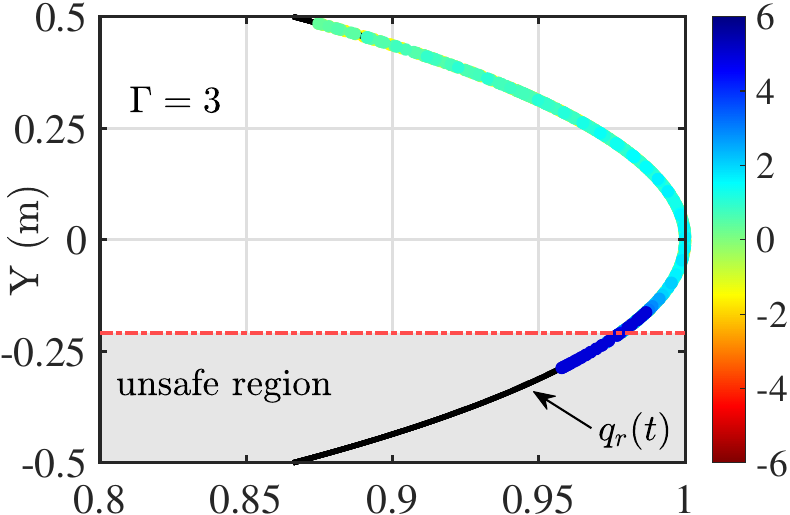}
        \par\vspace{2mm}
        \includegraphics[width=\textwidth]{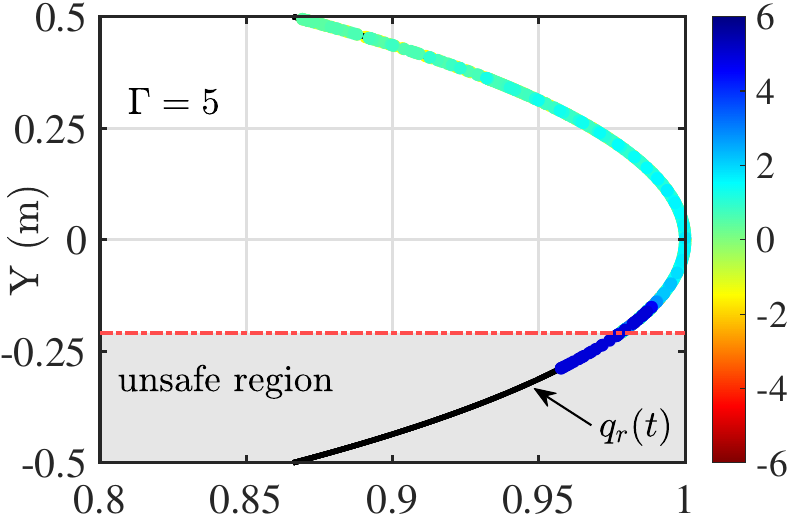}
        \par\vspace{2mm}
        \includegraphics[width=\textwidth]{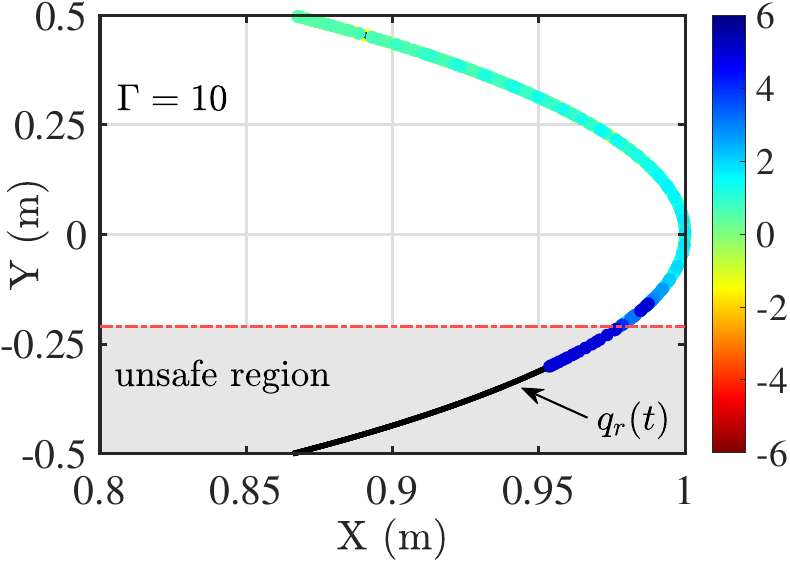}
        \text{\footnotesize{(b)}}
    \end{minipage}
    \hfill
    \begin{minipage}[b]{0.315\textwidth}\vspace{0pt}
        \centering
        \includegraphics[width=\textwidth]{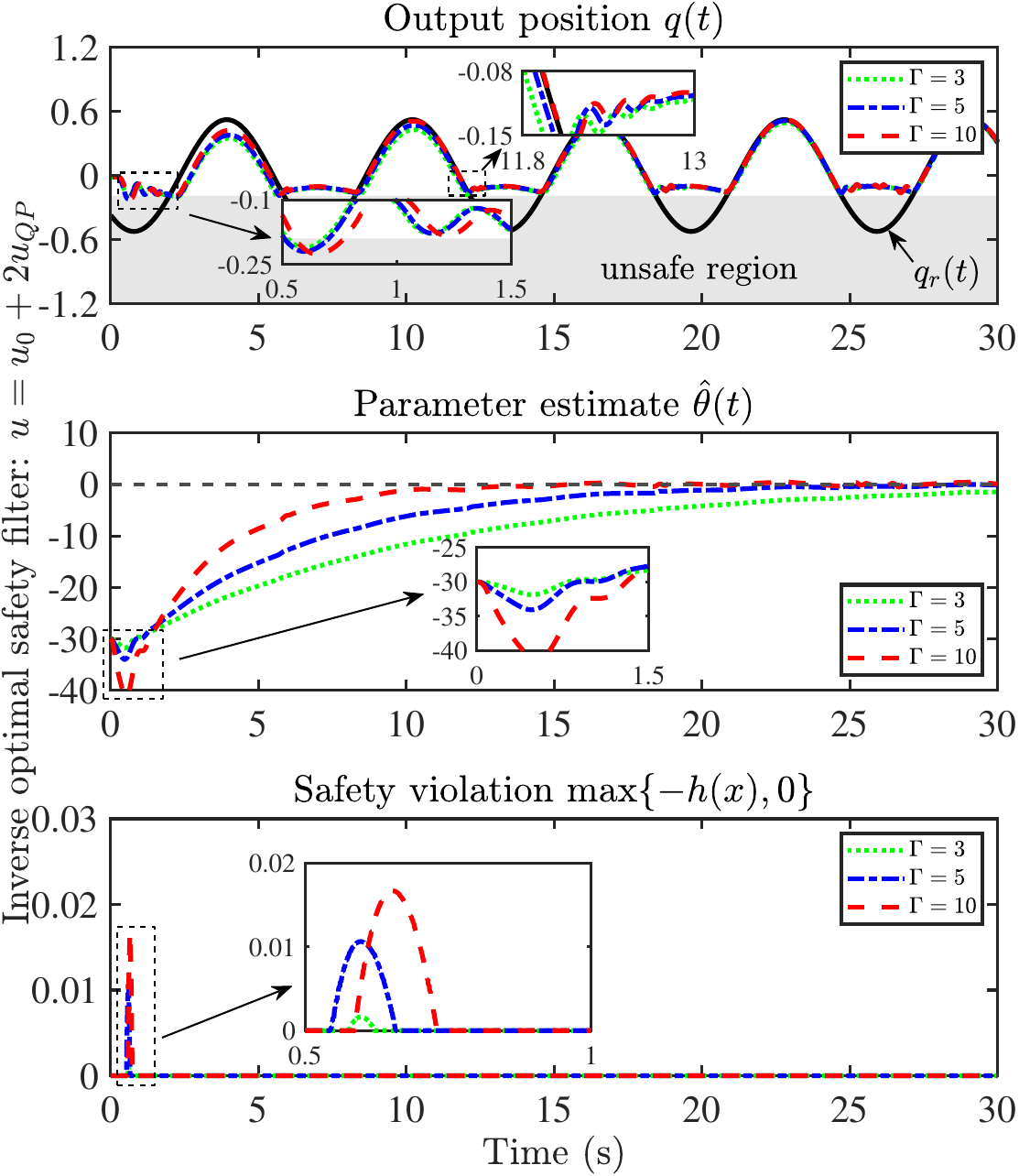}
        \text{\footnotesize{(c)}}
    \end{minipage}
    \hfill
    \begin{minipage}[b]{0.165\textwidth}\vspace{0pt}
        \centering
        \includegraphics[width=\textwidth]{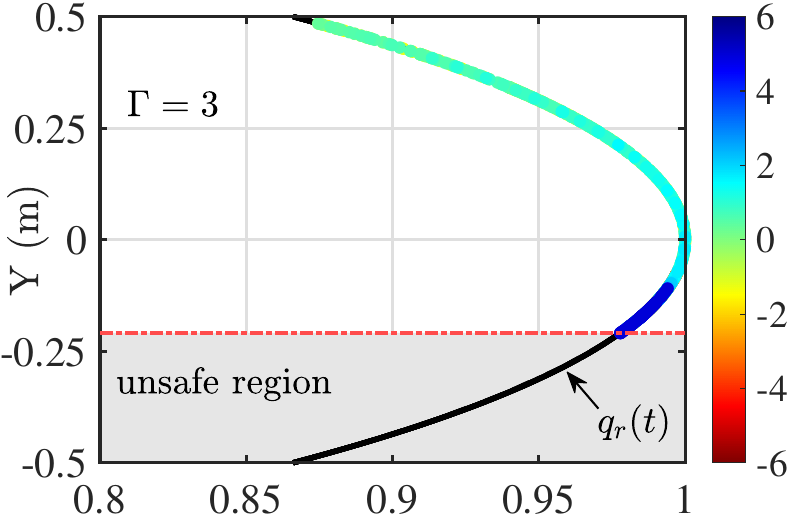}
        \par\vspace{2mm}
        \includegraphics[width=\textwidth]{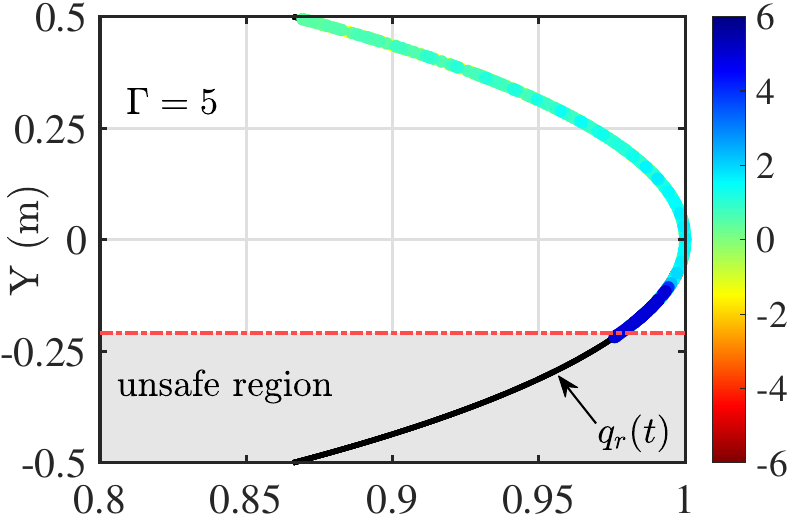}
        \par\vspace{2mm}
        \includegraphics[width=\textwidth]{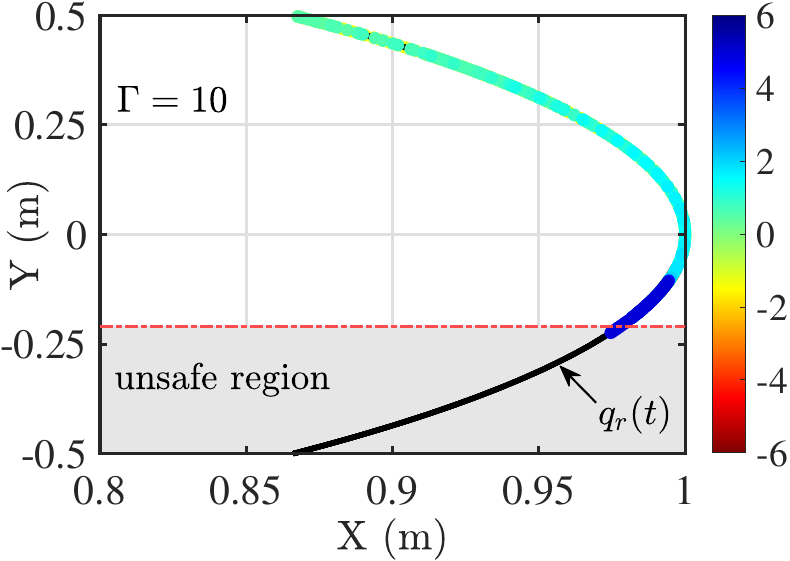}
        \text{\footnotesize{(d)}}
    \end{minipage}
    \caption{Experiment 2. Evolutions of the closed-loop signals under QP safety filter $u=u_0+u_{QP}$ and inverse optimal safety filter $u=u_0+2u_{QP}$ with different parameter $\Gamma$. Under QP safety filter: (a)-(b). (a) Output position, parameter estimate and safety violation with $\Gamma$ chosen as $3, 5, 10$; (b) X-Y plane of the output position $q(t)$ in $t\in[0,5]$s and the rainbow plots showing the control input $u(t)$. Under inverse optimal safety filter: (c)-(d). (c) Output position, parameter estimate and safety violation with $\Gamma$ chosen as $3, 5, 10$; (d) X-Y plane of the output position $q(t)$ in $t\in[0,5]$s and the rainbow plots showing the control input $u(t)$. }
    \label{fig:threecol}
\end{figure*}

\subsection{Experiment Validations}

All experiments are implemented in C++17 and executed on a computer equipped with an Intel Core i7-12700H CPU, running Ubuntu 20.04 with ROS Noetic. The generated torque commands were applied at a control frequency of 1 kHz. The setup of the experiment is shown in Fig.~\ref{franka}.

\emph{Experiment 1: Output trajectory tracking with safe and unsafe initializations.} Let $x_1=q$, $x_2=\dot{q}$. The constrained function is  $h(x)=x_1-h_s$, with $h_s=-\frac{\pi}{15}$. The design parameters and functions  are chosen as $c_1=c_2=10$, $\varsigma_2=4$, $\upsilon=2$, $\Gamma=5$,  $\beta=\lambda=2$, $\alpha_1(s)=\alpha_2(s)=25s$ and $\gamma(s)=s^2$. The control objective is to make the output position $q(t)$ follow the trajectory $q_r(t)=-\frac{\pi}{6}\sin(t+\frac{\pi}{4})$, while keeping $h(x)\geq0$ all the time. Both the nominal controller $u=u_0$ designed by adaptive modular design and the inverse optimal safety filter $u=u_0+\beta u_{QP}$ are applied to the manipulator. The experiments are carried out under safe and unsafe initializations:
\begin{itemize}
\setlength{\labelsep}{0.5em}
\setlength{\itemsep}{0.3em}
    \item Safe initialization: $q(0)=0$, $\dot{q}(0)=0$ and  $\hat{\theta}(0)=-30$.
    \item Unsafe initialization: $q(0)=-0.68$, $\dot{q}(0)=0$ and  $\hat{\theta}(0)=-30$.
\end{itemize}
Experiment results are shown in Fig.~\ref{ex_figure1_tra}. As shown in Fig.~\ref{ex_figure1_tra} (a), (b), (c) and (d), under safe initialization, the safety constraint is violated during the interval $t \in [0,5)$s because the parameter estimate $\hat{\theta}$ is still being learned. As $\hat{\theta}$ gradually converges to the true value $\theta$, the safety constraint is not violated thereafter. The maximum of the safety violation does not exceed the bound computed by (\ref{h:geq:eta0_pre}) and (\ref{h:geq:eta0}), specifically, $\max\{-h(x), 0\} < 0.72$. As shown in Fig.~\ref{ex_figure1_tra} (e), (f), (g) and (h), under unsafe initialization, the output position $q(t)$ will be controlled to the safe region first rather than tracking the reference $q_r(t)$. As the parameter estimate $\hat{\theta}$ converges to the true value fast, safety constraint is always satisfied after $q(t)$ enters the safety region.

%

\emph{Experiment 2: Comparison with the CBF-QP safety filter under different parameter learning evolutions.} In this experiment, all the functions and design parameters are chosen the same as Experiment 1, except that $\Gamma$ is chosen as $3,5,10$, respectively. Both the inverse optimal safety filter $u=u_0+2u_{QP}$ and the typical QP safety filter $u=u_0+u_{QP}$ are applied to the robotic manipulator. Experiment results are shown in Fig.~\ref{fig:threecol}. As shown in Fig.~\ref{fig:threecol} (a), (c), the middle and bottom ones, in $t\in[0,1.5)$s, with a larger $\Gamma$, $\hat{\theta}$ is being learned but initially updated in an incorrect direction, leading to a larger safety violation. As $\hat{\theta}$ converges toward the correct direction and the true value, the safety violation no longer occurs. As shown in Fig.~\ref{fig:threecol} (a), (c), the top and bottom ones, with the same $\Gamma$, the safety violation under the typical CBF-QP safety filter is more severe, i.e., larger, longer and more frequent, than that under the inverse optimal safety filter. This improvement arises because the inverse optimal safety filter enhances safety by scaling the QP modification to the nominal control with a factor of $\beta = 2$. As a tradeoff, however, it requires a higher control effort compared to the QP-based filter, as illustrated in Fig.~\ref{fig:threecol} (b) and (d).

\section{Concluding remarks}

In this work, we propose a high-order adaptive inverse optimal safety filter for uncertain robotic manipulators. The considered uncertainties are two parts: parametric uncertainties and input uncertainties. We propose an adaptive modular design method with an $x$-swapping identifier to deal with the parametric uncertainties.  This approach provides considerable flexibility in the selections of parameter learning law most suitable for the problem at present, as it decouples the designs of nominal controller, adaptation law and safety filter. With respect to input uncertainties, we employ the gain margin of inverse optimality to cope with them. We provide provable guarantees that the inverse optimal safety filters possess gain margin, which ensures ISSf even though there are certain level uncertainties in the input or the control gain functions.

\section*{Appendix}
\renewcommand{\thesubsection}{A.\arabic{subsection}}
\setcounter{subsection}{0}
\renewcommand{\theequation}{A.\arabic{equation}}
\setcounter{equation}{0}

\subsection{Proof of Theorem 1}
Substituting (\ref{lx}) into (\ref{Ju}), it yields that
\begin{align}\label{Ju_proof}
    &  J(u-u_0)
    \nonumber \\
    & = \inf_{\tilde{\theta}\in\Omega_\theta}\Big\{\lim_{t\rightarrow\infty}
  \Big[2\beta\psi_{r-1}\big(x(t)\big)
  \nonumber \\
  & \quad
  -2\beta\int_{0}^{t}(
  L_f\psi_{r-1}
  + L_F\psi_{r-1}\theta
  + L_g\psi_{r-1}u)d\tau
  \nonumber \\
  & \quad
  + \beta\lambda\int_{0}^t
  \Big(\frac{2}{\lambda}L_F\psi_{r-1}\tilde{\theta}
  + \ell_\gamma(2|L_F\psi_{r-1}|)
  +\gamma\Big(\frac{|\tilde{\theta}|}{\lambda}\Big)
  \Big)d\tau
  \nonumber \\
  & \quad
  - \int_0^t\Big(
     (u-u_0)^TR_2(u-u_0)
   - 2\beta L_g\psi_{r-1}(u-u_0)
  \nonumber \\
  & \quad
   + \beta^2L_g\psi_{r-1}R_2^{-1}(L_g\psi_{r-1})^T\Big)d\tau
   \Big]
   \Big\}
  \nonumber \\
  & = 2\beta\psi_{r-1}\big(x(0)\big)
  + \inf_{\tilde{\theta}\in\Omega_\theta}\int_0^\infty\Delta(\tilde{\theta})d\tau
  \nonumber \\
  & \quad
  -\int_0^\infty(u-u_0-\bar{u}^*)^TR_2(u-u_0-\bar{u}^*)dt
\end{align}
where
\begin{align}
\nonumber
    \Delta(\tilde{\theta}) & = \beta\lambda\Big(\frac{2}{\lambda}L_F\psi_{r-1}\tilde{\theta}
  + \ell_\gamma(2|L_F\psi_{r-1}|)
  +\gamma\Big(\frac{|\tilde{\theta}|}{\lambda}\Big)
  \Big)
\end{align}
By \cite[Lemma A1]{krstic1998inverse}, $2 L_F\psi_{r-1}\tilde{\theta}/\lambda\geq-\ell_\gamma(2|L_F\psi_{r-1}|)
  -\gamma(|\tilde{\theta}|/\lambda)$ holds. Thus, $\inf_{\tilde{\theta}\in\Omega_\theta}\int_0^\infty\Delta(\tilde{\theta})d\tau=0$ and the cost functional (\ref{Ju_proof}) is maximized at $u=u_0+\bar{u}^*$ and the maximum of (\ref{Ju_proof}) is $J_{\max}=2\beta\psi_{r-1}(x(0))$. Applying the control law (\ref{u_op}) to (\ref{sys_x}) and by (\ref{lx_leq}), we have
\begin{align}\label{dpsir-1}
    \dot{\psi}_{r-1}
  & = L_f\psi_{r-1}
  + L_F\psi_{r-1}\hat{\theta}
  + L_F\psi_{r-1}\tilde{\theta}
  + L_g\psi_{r-1}u_0
  \nonumber \\
  & \quad
  + \beta L_g\psi_{r-1}R_2^{-1}(L_g\psi_{r-1})^T
  \nonumber \\
  & \geq -\alpha_r\circ\psi_{r-1}(x)
  - \frac{\lambda}{2}\gamma\Big(\frac{|\tilde{\theta}|}{\lambda}\Big)
\end{align}
Choose $\varphi(s)=\lambda/2\gamma(s/\lambda)$, then from (\ref{dpsir-1}), we have
\begin{align}\label{dpsir-3}
    \dot{\psi}_{r-1} \geq -\alpha_r\circ\psi_{r-1}(x) - \varphi(|\tilde{\theta}|)
\end{align}
With (\ref{psi}) and (\ref{dpsir-3}), by \cite[Theorem 1 and Corollary 1]{lyu_tac}, system (\ref{sys_x}) is ISSf on $\mathcal C_0$ and the set $\mathcal C_\theta$ is robustly forward invariant. With (\ref{dpsir-3}) and the design of $\psi_r$ in (\ref{psi}), we have
\begin{align}\label{dpsir-2}
    \psi_r(x) \geq - \varphi(|\tilde{\theta}|)
\end{align}
With (\ref{psi}) and (\ref{dpsir-2}), then by \cite[Theorem 1]{lyu_tac}, there exists a function $\chi\in KL$ such that $|x(t,x_0,\tilde{\theta})|_{\mathcal C_\theta}\leq\chi(|x_0|_{\mathcal C_\theta},t)$ holds for all $x_0\in \mathbb R^n$, $\tilde{\theta}\in L_\infty^m$ and $t\geq0$, if system (\ref{sys_x}) is forward complete. Then by \cite[Proposition 2.5]{lin1996smooth}, system (\ref{sys_x}) is uniformly globally asymptotically stable with respect to $\mathcal C_\theta$.

\subsection{Proof of Theorem 2}

Since the filter in (\ref{u_op}) is an inverse optimal safety filter for system (\ref{sys_x}) with respect to the cost functional (\ref{Ju}), the following HJI equation holds
\begin{align}\label{hji}
    &\frac{l(x,\hat{\theta},u_0)}{2\beta} + L_f\psi_{r-1}
    + L_F\psi_{r-1}\hat{\theta} + L_g\psi_{r-1}u_0
    \nonumber \\
    & -\frac{\lambda}{2}\ell_\gamma(2|L_F\psi_{r-1}|)
    + \frac{\beta}{2}L_g\psi_{r-1}R_2^{-1}(L_g\psi_{r-1})^T=0
\end{align}
Computing the derivative of $\psi_{r-1}$ along the solution of closed-loop system (\ref{u_op}), (\ref{sys_gainmargin}) yields that
\begin{align}\label{dpsir-1:margin}
    \dot{\psi}_{r-1} = L_f\psi_{r-1} & + L_F\psi_{r-1}\hat{\theta}
    + L_F\psi_{r-1}\tilde{\theta}
    \nonumber \\
    & + \kappa L_g\psi_{r-1}[u_0+\beta R_2^{-1}(L_g\psi_{r-1})^T]
\end{align}
Now we prove above cases in succession.

\textbf{i)} By (\ref{hji}), (\ref{dpsir-1:margin}) and \cite[Lemma A1]{krstic1998inverse}, and with the facts that $\kappa\in[1/2,\infty)$, $L_f\psi_{r-1}+L_F\psi_{r-1}\hat{\theta}\leq0$ and $L_g\psi_{r-1}u_0\leq0$, we have
\begin{align}\label{case1}
    \dot{\psi}_{r-1} & = -\frac{\kappa}{\beta}l(x,\hat{\theta},u_0)
    + \kappa\lambda\ell_\gamma(2|L_F\psi_{r-1}|)
    + L_F\psi_{r-1}\tilde{\theta}
    \nonumber \\
    & \quad -(2\kappa-1)(L_f\psi_{r-1}+L_F\psi_{r-1}\hat{\theta})
    -\kappa L_g\psi_{r-1}u_0
    \nonumber \\
    & \geq -2\kappa\alpha_r\circ\psi_{r-1}(x)
    - \kappa\lambda\gamma\big(|\tilde{\theta}|(2\kappa\lambda)^{-1}\big)
\end{align}
Hence, the closed-loop system (\ref{u_op}), (\ref{sys_gainmargin}) is ISSf for any $\kappa\in[1/2,\infty)$.

\textbf{ii)} Combining (\ref{hji}) with (\ref{dpsir-1:margin}), we have
\begin{align}\label{case2}
    & \dot{\psi}_{r-1} = -\frac{l(x,\hat{\theta},u_0)}{2\beta}
    + (\kappa-1)L_g\psi_{r-1}u_0
    + \frac{\lambda}{2}\ell_\gamma(2|L_F\psi_{r-1}|)
    \nonumber \\
    & \quad \quad
    + L_F\psi_{r-1}\tilde{\theta}
    +(\kappa-\frac{1}{2})\beta L_g\psi_{r-1}R_2^{-1}(L_g\psi_{r-1})^T
\end{align}
Given that $\kappa\in[1,\infty)$ and $L_g\psi_{r-1}u_0\geq0$, (\ref{case2}) is reduced to
\begin{align}\label{case2_2}
    \dot{\psi}_{r-1}
    & \geq -\alpha_r\circ\psi_{r-1}(x) - \frac{\lambda}{2}\gamma(|\tilde{\theta}|\lambda^{-1})
\end{align}
Thus, the closed-loop system (\ref{u_op}), (\ref{sys_gainmargin}) is ISSf for any $\kappa\in[1,\infty)$.

\textbf{iii)} Rewrite (\ref{dpsir-1:margin}) as
\begin{align}
\dot\psi_{r-1} & =(1-\kappa)\big(L_f\psi_{r-1}+L_F\psi_{r-1}\hat\theta\big)
    +\kappa\big[L_f\psi_{r-1}+L_F\psi_{r-1}\hat\theta
    \nonumber \\
    & \quad
    + L_g\psi_{r-1}u_0+L_g\psi_{r-1}R_2^{-1}(L_g\psi_{r-1})^T\big]
    \nonumber \\
    & \quad
    +L_F\psi_{r-1}\tilde\theta
    +\kappa(\beta-1)L_g\psi_{r-1}R_2^{-1}(L_g\psi_{r-1})^T.
\end{align}
For $\kappa\in(0,1]$, the first and the last terms are nonnegative because  $L_f\psi_{r-1}+L_F\psi_{r-1}\hat\theta\ge0$ and $\beta\ge2$. By (\ref{lx_leq}) and \cite[Lemma A1]{krstic1998inverse}, we have
\begin{equation}
\dot\psi_{r-1}\ge-\kappa\alpha_r\circ\psi_{r-1}(x)-\kappa\gamma\big(|\tilde\theta|/(2\kappa)\big).
\end{equation}
Hence the closed-loop system (20), (23) is ISSf for any $\kappa\in(0,1]$.

\textbf{iv)} Since $L_g\psi_{r-1}u_0\ge0$, (A.8) yields (A.9) for any $\kappa\ge1$, as in ii). Since $L_f\psi_{r-1}+L_F\psi_{r-1}\hat\theta\ge0$, the argument in iii) gives ISSf for any $\kappa\in(0,1]$. Hence ISSf holds for any $\kappa>0$.

\subsection{Proof of Theorem 3}

With $R_2$ given in Theorem~3, $R_2^{-1}=\max\{0,-\omega\}/|L_g\psi_{r-1}|^2$.
It follows from (\ref{explicit_solution}) that $u_{QP}=R_2^{-1}(L_g\psi_{r-1})^T$. By Assumption~1, $L_g\psi_{r-1}(x)\neq0$ and thus, (\ref{explicit_solution}) is well defined. Substituting $u=u_0+u_{QP}$ into (\ref{sys_au}), it yields that
\begin{align}
    \dot{\psi}_{r-1}
    & = \omega(x,\hat{\theta},u_0) - \alpha_r\circ\psi_{r-1}(x)
    + L_g\psi_{r-1}u_{QP}
    \nonumber \\
    & = - \alpha_r\circ\psi_{r-1}(x)  + \max\{0,\omega\}
    \nonumber \\
    & \geq - \alpha_r\circ\psi_{r-1}(x)
\end{align}
Thus, the controller $u=u_0+u_{QP}$ ensures safety of (\ref{sys_au}) and is of the form (\ref{u_th1}), then by Theorem 1, the results hold.

\subsection{Proof of Theorem 4}
By \cite[Ch.~5]{krstic1995nonlinear}, the identifier (\ref{x_swapping}) with the update law (\ref{dkappa}) ensures $\tilde{\theta}\in\mathcal L_\infty$ and $\epsilon,\dot{\hat{\theta}}\in\mathcal L_2\cap\mathcal L_\infty$. With $u=u_0$, inequality (\ref{dz}) shows that the closed loop is ISS with respect to $\tilde{\theta}$. As a result, $z$ is bounded, and so are all the closed-loop signals. The convergence of the tracking error follows from the modular design results in \cite[Ch.~5]{krstic1995nonlinear}.



%

\end{document}